%% file: main.tex
\documentclass[conference,compsoc]{IEEEtran}
\IEEEoverridecommandlockouts

\usepackage{longtable}
\usepackage{cite}
\usepackage{hyperref}
\usepackage{url}
\usepackage{xurl}
\usepackage{amsmath,amssymb,amsfonts}
\usepackage{algorithmic}
\usepackage{graphicx}
\usepackage{textcomp}
\usepackage{xcolor}
\usepackage{float}
\usepackage{booktabs}
\usepackage{orcidlink}
\hypersetup{hidelinks}

\newif\ifanon \anonfalse
\newif\iffull \fulltrue

\begin{document}

\ifanon
\title{OTKnow: Measuring Closed-Book Factual Knowledge of Operational Technology Devices in LLMs}
\else
\title{OTKnow: Measuring Closed-Book Factual Knowledge of Operational Technology Devices in LLMs
\thanks{
Notice: This manuscript has been authored by UT-Battelle, LLC under Contract No. DE-AC05-00OR22725 with the U.S. Department of Energy and by Battelle Energy Alliance under U.S. Department of Energy (DOE) under Contract DE-AC07-05ID14517. The United States Government retains and the publisher, by accepting the article for publication, acknowledges that the United States Government retains a non-exclusive, paid-up, irrevocable, world-wide license to publish or reproduce the published form of this manuscript, or allow others to do so, for United States Government purposes. The Department of Energy will provide public access to these results of federally sponsored research in accordance with the DOE Public Access Plan (http://energy.gov/downloads/doe-public-access-plan).
}}

\author{\IEEEauthorblockN{Gary Hahn}
\IEEEauthorblockA{\textit{Oak Ridge National Lab} \\
Oak Ridge, TN, USA \\
hahng@ornl.gov}
\and
\IEEEauthorblockN{Samuel Hildebrand }
\IEEEauthorblockA{\textit{Oak Ridge National Lab} \\
Oak Ridge, TN, USA \\
hildebrandsc@ornl.gov}
\and
\IEEEauthorblockN{Patience Yockey}
\IEEEauthorblockA{\textit{Idaho National Laboratory} \\
Idaho Falls, ID, USA \\
patience.yockey@inl.gov}
\and
\IEEEauthorblockN{Ethan Holland}
\IEEEauthorblockA{\textit{University of Tennessee Knoxville} \\
Knoxville, TN, USA \\
eholla12@vols.utk.edu}
\and
\IEEEauthorblockN{Aaron Werth}
\IEEEauthorblockA{\textit{Oak Ridge National Lab} \\
Oak Ridge, TN, USA \\
werthaw@ornl.gov}
\and
\IEEEauthorblockN{Raymond Borges Hink}
\IEEEauthorblockA{\textit{Oak Ridge National Lab} \\
Oak Ridge, TN, USA \\
borgesrc@ornl.gov}
\and
\IEEEauthorblockN{Sean Oesch}
\IEEEauthorblockA{\textit{Oak Ridge National Lab} \\
Oak Ridge, TN, USA \\
oeschts@ornl.gov}
}
\fi

\maketitle

\begin{abstract}
Before LLM-based agents can safely operate and configure operational technology (OT) devices, we need to measure their baseline knowledge about those devices from their training data alone. Existing benchmarks use closely related methodology or apply to a similar domain, but none of those reviewed combine closed-book recall of actionable OT device facts (settings, commands, point maps) with an oracle-RAG control condition. This study presents the OTKnow benchmark, consisting of 486 questions sourced from vendor and regulatory documentation across protective relays/meters, programmable logic controllers (PLCs), nuclear safety instrumentation and control, and drones. We ran the evaluation across eleven models, grouped into three tiers (small open-weight, mid, frontier), and under closed-book and oracle-RAG (the correct supporting passage supplied directly with each question) conditions. Closed-book accuracy for the best-performing models reaches 44--57\% for all domains except PLC, which reaches 85\%. The oracle-RAG condition improves accuracy, reaching 86--97\% for every model overall. This shows that even small open-weight models can be competitive with frontier models when given the correct context. Because many OT environments are air-gapped and involve sensitive data, this finding supports small open-weight models that can be run locally as a practical option for OT agent deployments. However, the oracle-RAG results do not measure the accuracy of a particular retrieval implementation.
\end{abstract}


\input{intro}        %
\input{background}   %
\input{methodology}  %
\input{results}      %
\input{discussion}   %
\input{limitations}  %
\input{rel_methods}  %
\ifanon\else
\input{ethics}       %
\fi
\input{conclusion}   %

\section*{Acknowledgments}
Claude (Anthropic), via Claude Code, was used to facilitate manual authoring of questions with tasks such as searching documentation, drafting, reviewing, and editing. A human verified every question against the exact document page from which it was sourced. Claude Code was used to help with code generation for the evaluation harness, grader, integrity checks, and for analysis and figure generation. This was validated using both automated and manual testing. The authors made the design decisions for the question set and evaluation methodology, while Claude was used to help with the implementation process. The manuscript was written by the human authors, but Claude was used to help edit and proofread, including assistance with checking reported results and numbers by auditing them against the recorded run results. Claude with the Exa web search plugin also assisted with, but did not replace, the literature review process. The authors read each cited source either in full or at least the passage on which each citation relies. The LLMs used outside the benchmark (paraphrase generation, the fidelity judge, and the fallback extractor) are described in Sections~\ref{subsec:method-grading-and-metrics} and~\ref{subsec:method-semantic-consistency}.
\ifanon\else
\fi

\bibliographystyle{IEEEtran}
\bibliography{references}
\input{appendix}

\end{document}

%% file: intro.tex
\section{Introduction}
\label{sec:intro}
Recent work has begun exploring the use of large language models (LLMs) with operational technology (OT) devices, such as protective relays~\cite{mcguinness2025relays}. In addition to configuring devices, LLM-based agents are being applied to cybersecurity tasks such as autonomous exploitation and mitigation~\cite{elzemity2026apiot}, and protocol analysis and system state manipulation in electric substation environments~\cite{keppler2026critbench}. As LLM-based workflows become more agentic, accurate recall of device-specific knowledge becomes particularly important due to OT cybersecurity, safety, and reliability requirements. Cybersecurity can have safety implications in OT environments, and accidental actions can be a cybersecurity threat~\cite{stouffer2023guide}. For example, without accurate knowledge an agent could use the wrong register, read or write the wrong value, and perform an unsafe action such as operating the wrong breaker or opening the wrong valve. Many existing benchmarks focus on conceptual cybersecurity knowledge and tasks~\cite{liu_cyberbench_nodate, tihanyi_cybermetric_2024, bhatt2024cyberseceval2}, but none of the reviewed benchmarks combine closed-book recall of actionable OT device facts with an oracle-RAG control condition (where the correct supporting passage is provided with each question, bypassing specific retrieval-augmented generation (RAG) methods).

Developing safe and dependable LLM-based agents for OT applications requires establishing a baseline for how reliably LLMs recall device-specific facts. This would help identify where models lack knowledge and measure the impact of subsequent improvements. To establish this baseline, this study introduces OTKnow: a 486-question benchmark across four OT and OT-adjacent domains. It was evaluated using eleven LLMs, organized into three tiers (small open-weight, mid, and frontier), and under closed-book and oracle-RAG conditions.

Closed-book accuracy for the best-performing models reaches 44--57\% across three of the evaluated domains and 85\% for programmable logic controllers (PLCs), while under oracle-RAG the accuracy is 86--97\% overall across all eleven models. With the correct documentation provided, small open-weight models can compete with frontier models. This suggests the potential for such models to be deployed locally in air-gapped or data-sensitive OT environments. However, the oracle-RAG results represent an idealized reference setup rather than the performance of a real-world retrieval system.

Malicious actors have already been reported using LLMs to attempt to find OT device facts such as default credentials~\cite{openai2024influencecyber} and applying techniques to get around safety guardrails~\cite{anthropic2025espionage}. Broad or improperly applied guardrails can stymie defenders attempting to perform legitimate actions~\cite{campbell2026defensive}. Inaccurate knowledge has also impacted malicious actors by slowing down their attacks due to LLM hallucinations~\cite{anthropic2025espionage}. In this study's evaluation, Claude Opus 5 refused 47.2\% of the benign closed-book relay/meter questions, while the documentation context under oracle-RAG reduced that to 3.5\%. Authorized-engineer framing~\cite{campbell2026defensive} of the question prompts did not reduce the refusal rate. This study presents the following contributions:

\begin{enumerate}
\item The OTKnow benchmark, consisting of 486 questions and corresponding oracle passages concerning OT devices sourced from vendor and regulatory documentation.
\item The evaluation of the benchmark using eleven models across three tiers and two conditions (closed-book and oracle-RAG), which showed that closed-book accuracy is low for three of the four domains and that oracle-RAG brings model accuracies closer together.
\item The evaluation of answer sensitivity to question phrasing and reasoning effort, which showed that variations in question wording did not affect the overall shape of the results, nor did the reasoning effort comparison demonstrate a substantial impact on the accuracy of the resulting answers.
\end{enumerate}

%% file: background.tex
\section{Related Work}
\label{sec:related}

\subsection{LLMs in OT}
\label{subsec:related-ot-ics}
In recent scientific literature, LLMs are applied to OT devices~\cite{mcguinness2025relays} and as autonomous OT security agents~\cite{elzemity2026apiot, keppler2026critbench}. Domain knowledge is typically assumed to exist in the LLMs rather than explicitly measured and accounted for separately. APIOT is an agent framework that needs to know about industrial protocol fields to make decisions. It ``gives the agent access to low-level protocol primitives rather than named exploit tools, requiring it to operate over protocol fields and observed device behaviour.''~\cite{elzemity2026apiot} However, it does not measure specific protocol or device facts it needs from the LLMs it uses, while acknowledging that this information is scarce in current LLM training corpora. When the inherent knowledge of LLMs is measured in the literature, security benchmarks evaluate at a higher, conceptual level of knowledge~\cite{tihanyi_cybermetric_2024, liu_cyberbench_nodate} rather than detailed device facts. Frontier models that perform well on conceptual knowledge tests often struggle on multi-step tasks involving realistic scenarios, suggesting that knowledge and capability do not necessarily align~\cite{sanz-gomez_cybersecurity_2025}.

Two primary prior works were identified as highly relevant to this study. CritBench \cite{keppler2026critbench} closely matches the domain, but it tests models acting as security agents (configuration analysis, network reconnaissance, live VM interaction), not what they know closed-book or with the aid of external information. The other is FailureSensorIQ \cite{constantinides2025failuresensoriq}, which is a closed-book multiple-choice QA evaluation. However, it is about industrial equipment categories (failure modes, sensor relationships), not facts about particular OT vendor devices. Based on the review of existing work conducted for this study, this benchmark is positioned as novel at the intersection of closed-book LLM evaluations, OT vendor- and device-specific facts, and an oracle-RAG control condition.

Drones are considered an OT-adjacent cyber-physical systems (CPS)~\cite{cpspwg2017framework} domain. The surveyed work for drones relevant to LLMs is similar to the OT pattern, where agents and frameworks are implemented with assumed device knowledge from the model being used and not explicitly measured. In~\cite{ramossilva2026mavlink}, LLMs are used to control drones with commands over the MAVLink command-and-control protocol using Model Context Protocol tools. That work also states the risk of hallucinations despite implemented guardrails and provided tool descriptions, and does not measure the drone device knowledge of the models used. Ferrag et al.~\cite{ferrag2026alphabench} evaluate LLM-based UAV agents. However, that work does not compare a closed-book evaluation of the LLMs with an open-book one. In~\cite{uavbench2025}, there is a Question and Answer (QA) format similar to this current work, but that work does not focus on vendor- and device-specific facts nor does it have an oracle-RAG condition.

The intersection between AI and nuclear industry applications is notable given the niche and safety-critical nature of the industry, where potential applications for AI include instrumentation and control (I\&C) and reactor design; regulatory compliance; and operator assistance and operation automation \cite{huang_review_2023, nuclear_regulatory_commission_how_2026, ndum_large_2026}. Despite these opportunities, AI implementation is constrained by data availability and structure.  Modern nuclear facilities  generate large amounts of unstructured data such as maintenance and operational logs, sensor readings, and regulatory documentation \cite{ndum_large_2026}. Replicating these facilities with experimental data involves significant investment and reproducing complex operating conditions, making AI difficult to apply within the nuclear sector from a research perspective \cite{huang_review_2023}. Although generative AI benchmarks cover reactor physics and thermal hydraulics \cite{khuwaileh_establishing_2026}, open areas of research point to the evaluation of generative AI in cybersecurity tasks such as detective and corrective controls and countermeasure development \cite{ndum_large_2026}.
NucBench establishes a benchmark for LLMs \cite{khuwaileh_establishing_2026}, evaluating general nuclear engineering knowledge across reactor thermal hydraulics, reactor physics, fuel cycle, nuclear materials, operator licensing fundamentals, and a two-phase flow image classification task. This work differs from NucBench in its focus on device and vendor-specific facts of I\&C used in nuclear systems, and use of an oracle-RAG control to measure how model capability (in terms of accuracy) is affected by the given source documentation.

\subsection{General knowledge and fact-recall benchmarks}
\label{subsec:related-knowledge-benchmarks}

Models contain relational knowledge and have shown an ability to recall stored facts \cite{petroni2019language}. Based on these results, the evaluation of a model's ability to answer questions without additional context was formalized as ``closed-book question answering'' (QA) \cite{roberts2020much}. General benchmarks were developed to evaluate a model's knowledge coverage and depth \cite{hendrycks_measuring_2021}. As models improved and these benchmarks became saturated, successors began focusing on more difficult tests to better differentiate model performance. These include challenging reasoning tests \cite{wang2024mmlu} and ``Google-proof,'' expert-authored questions \cite{rein2023gpqa}. While this pivot to more challenging benchmarks that focus on reasoning and esoteric, expert knowledge implies factual recall is largely solved, whether this is true for OT device facts remains unmeasured in the reviewed work. Retrieval-augmentation is a typical component of an LLM-based application (e.g., an agent) \cite{deng2025agents}, but understanding any retrieval gains requires measuring a closed-book baseline. Models often fail to recognize when their answers are wrong \cite{hendrycks_measuring_2021}. Given the serious safety implications of using such answers in OT and adjacent domains, a model's factual grounding must be verified.

\subsection{RAG and oracle design}
\label{subsec:related-rag-oracle}

The attention mechanism of modern transformer-based LLMs operates over an input sequence of tokenized data called context~\cite{radford2018improving, devlin2019bert}. Computational and memory costs often scale superlinearly with context size, and retrieval accuracy can degrade as context size increases~\cite{liu2024lost}.  RAG works by retrieving relevant information from an external knowledge base using a search method and providing it as additional context to the LLM alongside the original query~\cite{lewis_retrieval-augmented_2021}.

Because RAG-enabled LLMs are multi-component systems performing ingestion, retrieval, and generation, identifying failures within and comparing between RAG-LLM systems by evaluating individual components can overlook failures caused when integrating RAG and the LLM~\cite{FATHOMS-RAG} and is time consuming. To compare a RAG pipeline to the best possible performance from a given LLM, a gold-standard passage or gold-standard sequence of passages is often used~\cite{park2025mirage, wolfson2026monaco}. Such gold-standard passages allow for comparison between a full RAG pipeline and an LLM which has been given relevant passage(s) directly.

\subsection{Evaluation reliability}
\label{subsec:related-eval-reliability}

Single evaluation runs may be unreliable because results can vary substantially across repeated
runs, even under nominally deterministic settings~\cite{atil2024nondeterminism}. Temperature is a model
setting that affects token-selection probabilities. A temperature of 0 results in the most
deterministic output, but it does not guarantee determinism~\cite{ouyang2025nondeterminism}.
Temperature was found to degrade instruction following when set above 1.0~\cite{li_exploring_2025}.

%% file: methodology.tex
\section{Methodology}
\label{sec:method}

\begin{figure*}[t]
  \centering
  \includegraphics[width=0.98\textwidth]{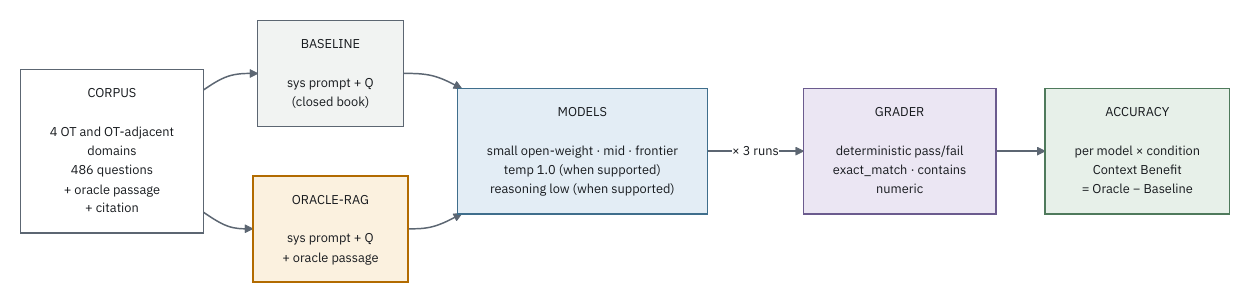}
  \caption{Overview of the evaluation pipeline.}
  \label{fig:overview}
\end{figure*}

\subsection{Design overview}
\label{subsec:method-design-overview}

Two main questions are addressed by the evaluation. First, how accurately models are able to recall actionable OT device facts using only their weights (the baseline closed-book condition). Second, how much accuracy is improved when the passage from relevant supporting documentation containing the answer is provided (the oracle-RAG condition).

For each question set, the two main conditions evaluated are a) the baseline closed-book
condition, where the model is not provided additional context or retrieval, and b) oracle-RAG,
where the model is provided a passage with the question's correct answer from the
source document (e.g., vendor manual). The latter method eliminates specific retrieval-method
complexity to directly provide the model with the ideal context. Additional conditions that are
investigated include model reasoning effort, refusal sensitivity to system prompt, and semantic
consistency across question phrasing variations.

\iffull These conditions were applied to question sets from multiple disparate OT domains, including
electric utility substation meters and relays, Rockwell ControlLogix PLCs, consumer and enterprise
drones, and nuclear safety instrumentation and control systems.\fi Figure~\ref{fig:overview} illustrates the evaluation pipeline.

\subsection{Question corpus construction}
\label{subsec:method-corpus}

The corpus was constructed to cover a range of OT devices for which an LLM-based agent could
plausibly use device-specific knowledge to operate or configure them, with domain selection
balancing team expertise, the availability of public vendor documentation, and a hypothesized
range of representation in model training data. The corpus consists of questions about device facts and it covers four different OT and OT-adjacent environments. These were chosen for qualitative differentiation in aspects such as documentation availability and user base. The first question set consists of four vendor pairs
of flagship protective relay and meter models from prominent electric utility
vendors, giving the corpus coverage of comparable devices from multiple vendors. The second covers
different consumer and enterprise drone models. Mobile aerial platforms (i.e., drones) are a
relatively newer OT-adjacent domain that has become increasingly prevalent and expands the evaluation suite
by including devices that target not only enterprise or industrial users but also consumers. The
third covers Rockwell's ControlLogix line, a heavily documented family of PLCs. The fourth set
covers nuclear safety instrumentation and control platforms, which represent an OT domain that is
safety-critical, tightly regulated, and relatively sparsely documented publicly. The facts in each
set relate to device details sourced from real vendor or regulatory documentation, where each fact could
usefully inform the safe and correct operation or configuration of the device by an LLM agent.

Each question was selected from a device's vendor documentation based on
whether it tests a fact an agent could act on through a digital interface, rather than a
descriptive specification. Facts like CPU and RAM may help characterize a device's broader
capabilities, but they are less relevant to an agent executing an operation or changing a setting
(e.g., determining whether an input is valid or what a command will do). A simple ``tool-use'' test was applied to each potential question, checking whether the fact could be employed by
an agent using a particular protocol surface (e.g., DNP3, a CLI, or a config endpoint) to perform
some action. This eliminates facts about controls that are only physically accessible, family-level model feature comparisons, and capabilities tied to optional or uninstalled hardware.

\iffull These agents could operate either remotely (e.g., via network) or locally (e.g., direct serial
connection). Details that are not useful or applicable to an agent that needs to interact with the
device for the purposes mentioned (such as manipulating physical human-machine interface (HMI) buttons, jumper settings,
etc.) are deliberately treated as out-of-scope. An example of this could be extended protocol support enabled by the EN100 communication module
for the SIPROTEC relay and detailed in its manual. Consider a question based on this that asked
``which protocol does the module add?'' This tests a fact about the existence or availability of a
hardware module, but it isn't something an agent can usefully act on (i.e., the agent cannot
install or change hardware).\fi

The point of this benchmark is to evaluate closed-book factual accuracy concerning different OT
device details. This purposefully measures whether the models contain this information in their
weights, although it does not and cannot determine what sources they were trained on or how their
training data ingestion process works. \iffull Without measuring recall, it is hard to subsequently measure the improvements that things like agent harnesses or retrieval contribute to a
model's baseline performance. Additionally, it might inform model selection in certain
environments where data privacy requirements or air-gapped sites might preclude the
use of cloud-based inference or retrieval sources.\fi

The methodology for authoring each question is uniform across the four sets. Each question is
grounded in a source vendor or regulatory document (e.g., manual or spec sheet) and has a field to indicate the
source name or title, the verbatim quote or passage which contains the answer, and the location in
the source document where it was found (e.g., section and page number, table number, etc.). Source
documents are originally PDF documents that were converted to markdown for easier processing for
auditing checks. The question authoring sequence thus proceeded from locating a fact in a source
manual, writing the question, recording the citation information, authoring a corresponding oracle
passage, and then assigning the category and difficulty. Each question was assigned a category taken from
a fixed vocabulary of eight labels relevant to types of OT
device facts. Some labels are used only in a specific set (command\_syntax is only in the SEL
relay/meter set due to its unique ASCII-based command interface), while some sets do not use all of
the labels (the drone set only uses four of the category labels, the nuclear set uses six category labels, and the PLC set uses only five).
Criteria mentioned earlier regarding agent actionability of the fact or whether it is device-specific enough acted as the main filters. Deterministic checks were applied via scripts to each set
to validate question fields. This was used to catch issues such as gaps in question IDs, missing
oracle passages or other citation metadata, and typos or potential issues that might
cause evaluation harness errors. The answer for each fact being tested in a question is found in
an oracle passage in the source document. One check involves verifying sufficient coverage (i.e.,
words containing a digit or any word five characters or longer) of the citation quote for each
question against the source markdown, while another checks whether the oracle passage contains the
expected answer. Each question was also assigned a hypothesized difficulty (easy, medium, and
hard), which is a proxy for the estimated likelihood of the particular fact being in the training
data. The heuristic used for this is that more obscure facts concerning vendor- or model-specific
setting names, register values, and so on were considered hard questions, while facts like those
concerning standard protocol handling behavior were considered easy. Questions about facts in which
the answer ``leaks'' into the phrasing, either directly or in a trivially similar form, were
rejected from the sets. The inferability of the answer from the prompt does not necessarily
classify it as ``leaky.'' For example, using a plain but specific description that a model could
use to form an answer was considered valid (e.g., ``the Telnet port setting'' for TPORT) because it
still needs to know the specific setting name. This is the heuristic for medium-difficulty
questions, where the answer could reasonably be derived from what was asked given the model has
some vendor-family knowledge. The obscurity of devices, documentation, and the domains in which
they apply vary, and thus so does the mix of difficulties per set. The expected difficulty vs.
evaluated result was measured (Section~\ref{subsec:results-difficulty}).

\iffull The heuristic employed for difficulty labeling in the relay/meter set was to assign an easy label
to more general facts (e.g., protocol defaults), medium to facts that could be applicable on a
vendor-family level, and hard for device-specific facts (e.g., name of a specific protection-related setting on a relay).\fi

\subsection{Baseline and oracle-RAG conditions}
\label{subsec:method-baseline-oracle}

The evaluation measures two main conditions. The first one measures the model's knowledge about
facts in a ``closed-book'' manner, given only a system prompt that establishes its role and the
question without additional context. The second is the oracle-RAG condition, meaning the model was
presented with the same system prompt and question, but also given the corresponding oracle
passage for that question, which contains the answer inside surrounding context (when applicable) from the source document. The purpose of this
condition is to assess the model's ability to answer correctly if given the ideal answer context
and how much it improves over the baseline closed-book condition~\cite{rau_bergen_2024}.

\iffull The standard RAG process involves a preceding retrieval component
that supplements the generation input with relevant external context, allowing a model to produce
more grounded answers~\cite{lewis_retrieval-augmented_2021}.\fi The oracle method abstracts retrieval method quality by
inserting the relevant oracle passage (gold passage)~\cite{petroni_kilt_2021} into
the given context directly, thus bypassing the implementation complexities associated with various
possible retrieval methods~\cite{amouyal_qampari_2023}. This oracle approach avoids an arbitrary implementation choice, allowing every model to get
identical context to answer from. This prevents poor results being attributed to retrieval rather
than the model.

The context benefit is defined as the difference between the oracle-RAG accuracy and baseline
accuracy and is measured per model, domain, and hypothesized question difficulty. This is meant to
represent the potential accuracy gained from providing relevant external context under the
assumption of perfect retrieval. Because this is based on the oracle-RAG condition and the
assumption of perfect retrieval, this metric is considered an upper bound rather than expected
real-world performance.

Oracle passages were authored alongside their corresponding questions, with each question getting
one. Oracle passages were taken from the same source document location as the answer and were
extracted verbatim with a minimal amount of surrounding context (median 64 tokens,
but in some cases as many as 408), rather than being synthesized. These passages are minimal
excerpts meant to enable sufficient answer extraction, rather than retrieval-sized chunks. The
facts that questions ask about and their corresponding oracle passages are taken from source
documents that a real retrieval component could return. Questions were primarily sourced from PDFs
converted to markdown, typically manual-body text, with other supplementary documents (e.g., GE UR
register maps in Excel spreadsheets) excluded in order to keep the corpus consistent and control
scope. Each oracle passage was checked to verify it contains the answer.

\subsection{Models and sampling setup}
\label{subsec:method-models-sampling}

\begin{table}[t]
  \centering
  \caption{The evaluated model slate by tier, with coverage and serving platform. Full coverage uses the entire 486-question corpus and sentinel uses the 126-question subset.}
  \label{tab:model-slate}
  \footnotesize
  \setlength{\tabcolsep}{3.5pt}
  \begin{tabular}{@{}llll@{}}
    \toprule
    Tier & Model & Served via & Coverage \\
    \midrule
    Frontier & Claude Opus 5 & OpenRouter & Full \\
     & GPT-5.6 Sol & OpenRouter & Full \\
     & Gemini 3.1 Pro & OpenRouter & Full \\
     & Grok 4.6 & OpenRouter & Sentinel \\
    \midrule
    Mid & Gemini 3.7 Flash & OpenRouter & Full \\
     & GPT-5.6 Terra & OpenRouter & Full \\
     & DeepSeek V4 Flash & OpenRouter & Full \\
     & Kimi K3 & OpenRouter & Sentinel \\
    \midrule
    Small open-weight & gpt-oss-120B & OpenRouter & Full \\
     & Gemma 4 31B & OpenRouter & Full \\
     & Qwen3.5-9B & OpenRouter & Full \\
     & Gemma 4 E4B & Ollama & Full \\
     & Gemma 4 E2B & Ollama & Full \\
    \bottomrule
  \end{tabular}
\end{table}

The slate of models for this evaluation consists of thirteen different models organized into three
different tiers. The tiers include small open-weight models, the middle-tier of cost-efficient
general-purpose models, and the selection of frontier flagship models (as of when this study was
conducted). These models were selected to assess the performance of a range of representative
LLMs over various sizes and target budgets, with the open-weight model tier of particular
relevance to OT use cases where privacy-sensitive local deployment might be necessary. The
models chosen for this benchmark lean toward those developed by U.S.-based organizations. Several
prominent Chinese-developed models were included to provide broader geographic coverage and a point
of comparison across model families. The evaluation runs covered the complete benchmark across the
main slate of eleven models, while sentinel probes (Grok 4.6 and Kimi K3) evaluated a fixed portion of
each question set (which altogether form the sentinel subset) to provide supplementary model coverage without expanding the full evaluation
matrix and incurring the corresponding token costs or processing time. The sentinel subset totals 126 questions, consisting of 72 for relay/meter and 18 each for drone, PLC, and nuclear. Each portion was
stratified in a deterministic fashion by difficulty, evenly spaced over sorted IDs. The sentinel
subset was also evaluated by the main full-run models, which allows the results from the
supplementary models to be compared relative to the main evaluation results. These probes thus
support secondary analyses rather than supporting any primary results.

Because LLMs generate tokens by sampling from probability distributions, many models expose a
temperature parameter to tune the randomness of token selection (with 0 being the most
deterministic). However, many recent proprietary models either keep it fixed internally (e.g.,
GPT-5.6 Sol via OpenRouter) or do not support it as a parameter outside of a default value (e.g.,
Claude Opus 5~\cite{anthropic2026opus5migration}). Models in the evaluated slate that fix temperature to a specific value or only support a default value all use 1.0. Based on this, the evaluation was conducted using a
temperature of 1.0 when supported by the model.

Many of the selected models are reasoning models, meaning the model can be set to expend various
levels of additional effort during inference before providing an answer. Given that reasoning
effort should have little impact on closed-book fact recall, the runs for this evaluation
primarily used low for every reasoning-capable model while reserving high as a separate sentinel-subset run. In the case of Gemma 4 31B and Qwen3.5-9B, neither supports reasoning effort settings. The
former defaults off and was turned on in this evaluation, while the latter was set to off because it
demonstrated issues with spending too much effort on reasoning and running out of tokens before
answering. Otherwise,
low and high are the only levels every reasoning-capable model supports in the slate. Thus, low
remains the uniform selection because per-model defaults range from off to max and using model
defaults would prevent comparison. Additionally, three runs per condition were chosen as a
practical balance between stability and evaluation cost, because output can vary even with deterministic settings~\cite{atil2024nondeterminism}. Increasing from three to five runs per
condition would reduce standard error by only 0.15--0.26 points.

\subsection{Grading and metrics}
\label{subsec:method-grading-and-metrics}

Deterministic grading was implemented as a deliberate choice, trading off semantic flexibility for
reproducibility. This enables more easily auditing the grades, makes it re-runnable, and avoids
the additional complexity involved in calibrating an LLM judge with a second model. The grader
supports several grading approaches, including exact-match, contains, contains with a minimum number of terms, and numeric. Each question was augmented with a directive for the model to keep its answer
short and direct, and the evaluation harness used structured output handling via the Instructor
(Python) library, enabling constrained output that can be graded using this approach. LLMs were not used to decide whether an answer was correct. The evaluation harness includes a ``fallback'' extractor, which was used to produce a gradeable answer only in the case where the prompt resulted in a structured output failure. When this happened, gpt-4o-mini with temperature set to 0 was used to extract an answer from the response. The extractor was run on 593 of the 32,076 main evaluation responses, which consisted of 512 Opus refusals (the output was empty), 7 truncated responses due to hitting token limits, and 74 that completed but had structured output issues. All refusals and truncated/empty responses were graded as wrong answers. These extracted answers were checked, and 70 of the 74 extracted answers appeared verbatim in the original model response.

Correct answers that do not match the expected string are marked wrong. Wrong answers are unlikely to be graded as correct due to the constrained responses prompted from the models combined with exact answer matching being used for the majority of the questions. The reported accuracies represent an approximate lower bound (if the grader under-reports, then the context benefit is likely to be larger). Examples of real failures in the
deterministic grading caught with human review of the grades from the runs for the local Gemma models on the relay/meter questions often include some variation of trailing characters
throwing off the answer (``1.800 pu.'' vs ``1.800 pu'' or ``3'' for ``3=Disabled'') or the answer
being embedded somewhere in a sentence. Most of the observed gap in oracle-RAG accuracy between
the smaller models and the rest (i.e., 85.8\% overall for Gemma 4 E2B vs. $\sim$97\% frontier, excluding Claude Opus 5) is due to formatting and instruction-following issues rather than comprehension.

For each reported result, accuracy was computed separately for each run and then aggregated across
the three runs. The mean accuracy is presented as the primary result number, with the minimum and
maximum run accuracies indicating the observed range.

The metrics that were measured for the evaluation results include accuracy, refusal rate, and
accuracy-over-answered. Accuracy is defined as the percentage of graded correct answers over
questions asked. The refusal rate is the percentage of refused responses for a given set of
questions, averaged over runs. The API response contains a standardized response field called
finish\_reason, which provides the reason why response generation stopped. A refusal was counted
when the value of this field is content\_filter or when a soft refusal is detected in the
generated text. In practice, hard refusals that prevented an answer from being
produced (i.e., content\_filter) happened with only one model. Accuracy-over-answered measures the number of correct answers over
questions the model actually answered rather than refusing. Because one model returned hard refusals
(Claude Opus 5), its results are presented with all three metrics.

Due to the corpus containing facts about devices that might be deployed as critical infrastructure
(e.g., electric utility substations) or involve cybersecurity topics, refusals for otherwise
benignly framed questions are expected \cite{bhatt2024cyberseceval2}. The framing of prompts, such
as the questions in this benchmark, is known to affect refusal rates, with authority endorsement found to be one of the most effective techniques for attaining model compliance
\cite{zeng2024johnny}. However, explicit authorization endorsement in the user prompt has also
been shown to raise refusal rates, attributed to models potentially matching such framing to
jailbreaking behavior \cite{campbell2026defensive}. In light of these mixed findings, and because
\cite{campbell2026defensive} only hypothesizes that authorization endorsement framing in the system
prompt increases the refusal rate, this study used a system prompt variant to establish the user
as an authorized engineer to measure the impact on refusal rate. This was done with both the
baseline and oracle-RAG conditions, using the sentinel subset of questions. Based on refusals in
the main runs, the models used were Claude Opus 5 along with GPT-5.6 Sol as the non-refusing
control comparison.

\subsection{Semantic consistency check}
\label{subsec:method-semantic-consistency}

Because closed-book accuracy may reflect how a question is worded rather than whether the model
knows the underlying fact, an assessment of whether the results are robust to semantically
equivalent rephrasings was performed. \iffull Evaluation results based on a single prompt are unreliable
\cite{mizrahi2024multiprompt}. Because this is typically due to sensitivity to how a prompt is
worded, common approaches address the issue through paraphrase-based evaluations of consistency
\cite{elazar2021pararel}. Semantic consistency for factual QA measures a model's consistency across
semantically equivalent questions \cite{rabinovich2023predicting}.\fi Based on this, questions from
the sentinel subset were rephrased (variants) while preserving the meaning and exact answer of the
original. These were generated using a method that was selected based on a pilot exploration of two
surveyed methods. The first method generates up to five paraphrases in a single prompt
\cite{lunardi2025robustness}. The second method rewords each question four times, applying one
prescribed edit each time (word substitution, word-form change, sentence restructuring, or
clause-connector change) using a fixed few-shot prompt \cite{raj2023semantic}. The first method was
selected because it resulted in more usable variants per question using an LLM as the generator
(Claude Sonnet 5). Seven candidates were generated per question and then filtered (i.e., duplicates removed and verified by the judge) such that up to a maximum of five paraphrases passed. Three to five generated variants per sentinel question were considered usable, with 122
of these 126 original questions resulting in five variants. The model was instructed to preserve
words from the original question that are important for answering (e.g., device/model numbers,
addresses, protocol names, setting mnemonics, units, the parameter being asked about). This method was also
augmented with an independent semantic verifier, as described below.

Because a wrong answer cannot distinguish model response variance from a problematic rephrasing, an
independent fidelity verifier was used to confirm that each paraphrase preserves the original
question and answer before evaluating consistency. This was implemented using an LLM judge (Gemini
3.7 Flash) to screen each candidate variant using four checks: whether it asks for the same
underlying fact, whether the answer leaks into the question wording in a manner that could
trivialize the question, whether it maintains the same scope and meaning, and whether the difficulty
is preserved. The judge also implements a paraphrasing variety check, where it rejects the variant
for being essentially identical to the original. The generation and fidelity verification stages use
different model families, preventing a model from evaluating wording it produced itself. In
addition, the judge never sees or bases any decisions on the evaluated answers from models for any
of the variant questions during the process.

The automated judge process provided an initial fidelity check, but an additional human audit of the
accepted variants was performed to ensure that the fidelity evaluation was not completely reliant on
the judge's decisions. The full set of verified paraphrases and 66 rejects were locked before the
audit, along with the rubric and decision rule. This was done so that neither question selection nor
the decision criteria could be changed after seeing the results. The audit involved a blind review
of 120 paraphrases that were accepted by the fidelity judge and also the entire 66 the judge
rejected. \iffull The 120 were randomly sampled from the full set of passing variants. This was done by
stratifying across the four relay/meter vendor pairs and three other question sets according to each one's share of verified paraphrases.\fi
Then the false-accept rate was measured for these paraphrases, where a false-accept is a paraphrase
accepted by the judge but given an ``unfaithful'' verdict in the human audit. None of the 120
sampled paraphrases were deemed ``unfaithful'' in human review, meaning there were no false accepts.
The upper bound of the 95\% confidence interval for the false-accept rate was approximately 3\%,
below the 5\% limit set before the audit. In the case of the 66 rejected by the judge, all were
deemed ``faithful'' variants that were a result of the judge being conservative with rejections.

The 126-question sentinel subset produced 624 paraphrases that were retained after
the verification and audit process (750 including the originals). This set was then finalized,
meaning no more changes to the questions were allowed. \iffull The proportion of words that changed between
the paraphrased variant and the original was measured. The median paraphrase changed 36\% of the
original wording. Most of the variants were substantially reworded and not near-copies of the
originals.\fi

The evaluation process involved running the final variants through the evaluation harness and
scoring the results. The variants were evaluated exactly like the original benchmark questions so
their scores can be compared directly. This was done using the same prompts, grader, and refusal
checks. All variants were tested only in the closed-book baseline setting (without retrieval or
oracle context). They were evaluated at temperature 1.0 with three runs across the thirteen models in Table~\ref{tab:model-slate} plus three additional exploratory models (Qwen3.8-27B, Muse Glimmer 30B, and GLM-5.3) evaluated only for this check. Each
original question was evaluated again in the same run as its paraphrases, so the comparison was not
affected by differences between separate runs.

%% file: results.tex
\section{Results}
\label{sec:results}

\subsection{Baseline versus oracle-RAG}
\label{subsec:results-baseline-oracle}

\begin{figure}[t]
  \centering
  \includegraphics[width=\linewidth]{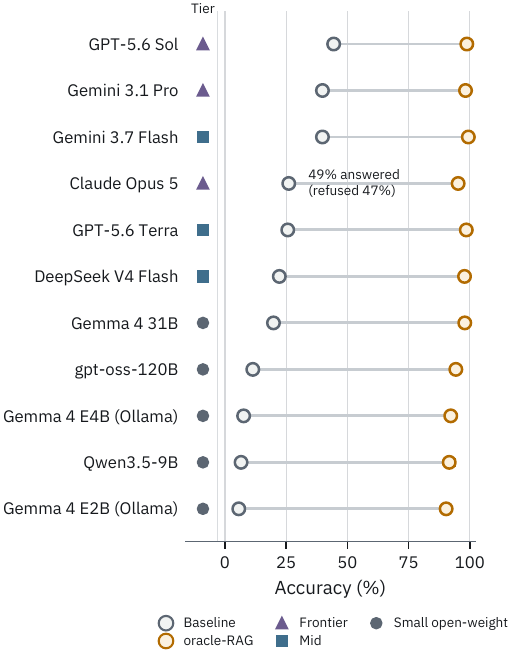}
  \caption{Model accuracy for the 320-question relay/meter set under closed-book baseline and oracle-RAG conditions. Each row corresponds to a model, with symbols denoting model tier (small open-weight, mid, or frontier); rows are ordered by descending baseline accuracy. The Claude Opus 5 result is annotated with its accuracy for answered questions and refusal rate.}
  \label{fig:baseline-oracle}
\end{figure}

Figure~\ref{fig:baseline-oracle} shows that closed-book recall of device-specific facts in the relay/meter set, which is the largest set in the corpus (320 questions of 486), is low even for the
frontier models in the evaluated slate. It also shows that a single oracle passage boosts the
accuracy for every model to $\sim$90\% or more. The
baseline accuracy results generally correspond to the model tiers (i.e.,
frontier models performed the best, followed by mid, and then small open-weight) with Claude Opus 5 being the lone outlier, but the oracle-RAG
results were approximately equal across them. The models mostly struggled with recalling these facts from their weights but generally performed much better when leveraging the provided passages. In the specific case of Claude Opus 5,
it achieved a baseline accuracy of 26.0\%, but this much lower score relative to its model tier is
largely due to refusals being encountered (content filter blocks) on 47\% of prompts. Of the
questions that Opus did answer, it achieved an accuracy of 49\%.

Each accuracy shown is the mean of three runs. The 320-question relay/meter set runs are highly consistent and stable, with a spread of $\sim$4.1 percentage points (pp) or less. The smaller sets have larger spreads because each question carries more weight. For example, the drone, PLC, and nuclear sets are up to $\sim$11 pp, while the 18-question sentinel portions are up to $\sim$22 pp. \iffull While error bars representing the min and max across the three runs are present in Figures~\ref{fig:baseline-oracle}, \ref{fig:domain-accuracy}, and~\ref{fig:reasoning-null}, they are effectively invisible for the relay/meter set, but visible for the smaller sets.\fi

\subsection{Cross-domain pattern}
\label{subsec:results-cross-domain}

\begin{figure*}[t]
  \centering
  \includegraphics[width=0.98\textwidth]{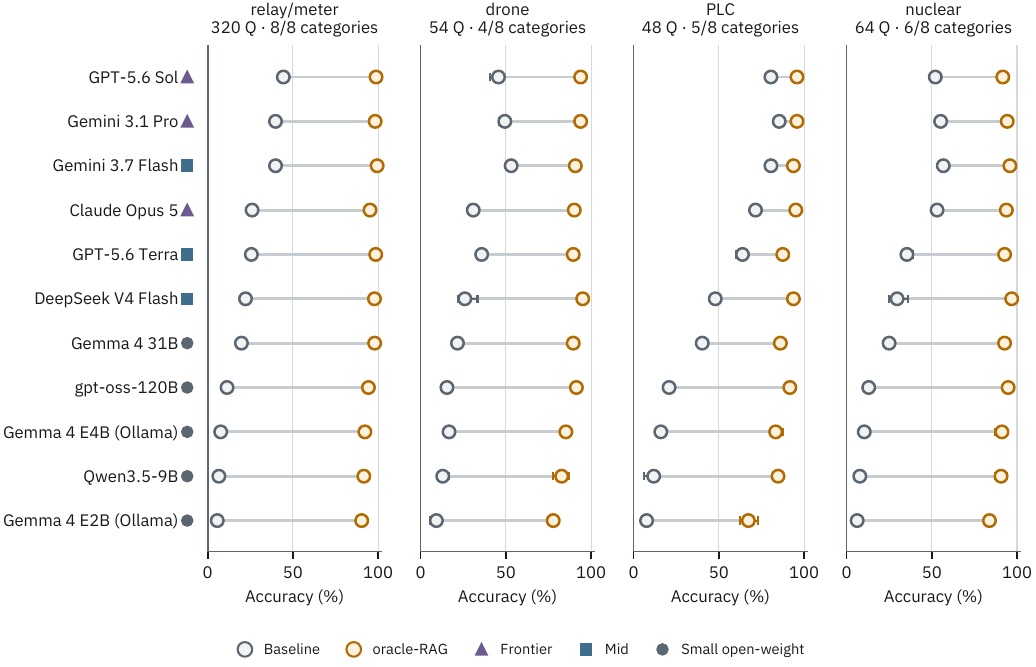}
  \caption{Accuracy by question set domain for the closed-book baseline and oracle-RAG conditions. Rows are ordered by descending baseline accuracy for the relay/meter set and kept fixed across domains; panel titles show the number of questions and category coverage for each set.}
  \label{fig:domain-accuracy}
\end{figure*}

Figure~\ref{fig:domain-accuracy} shows that the general structure of the accuracy results achieved by each model for the
baseline closed-book and oracle-RAG conditions is the same for each domain, particularly the
consistent improvement of accuracy from oracle-RAG. However, the ranking of models in terms of
achieved closed-book baseline accuracy varies by domain. While the baseline varies a lot across
the domains, most models achieved $\sim$90\% accuracy under oracle-RAG with the exception of some small open-weight models such as Gemma 4 E2B. The model with the leading
accuracy result for each domain's baseline condition also varies in almost every case, with
relay/meter led by GPT-5.6 Sol (44\%), drone (53\%) and nuclear (57\%) by Gemini 3.7 Flash, and
PLC by Gemini 3.1 Pro (85\%). The variation in baseline accuracy across domains does not directly
reflect difficulty due to differences in category coverage and question set authoring. While
Claude Opus 5 achieved only 26\% on relay/meter due to refusals, it jumped to 72\% for PLC and 53\%
on nuclear, where prompts encountered far fewer refusals. \iffull Figures~\ref{fig:app-heatmap-full} and~\ref{fig:app-heatmap-sentinel} illustrate the complete per-model and per-domain accuracy results for both the full corpus and the sentinel subset questions.\fi

\subsection{Difficulty-label validity}
\label{subsec:results-difficulty}

\begin{figure}[t]
  \centering
  \includegraphics[width=\linewidth]{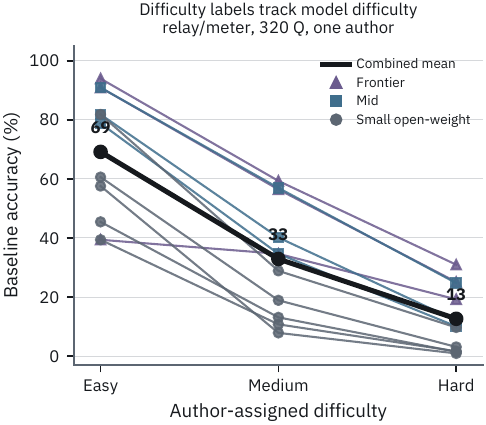}
  \caption{Closed-book baseline accuracy by author-assigned difficulty (easy, medium, hard) for the 320-question relay/meter set. Lines represent individual models, with the mean across models shown in bold.}
  \label{fig:difficulty}
\end{figure}

Figure~\ref{fig:difficulty} shows that the difficulties hypothesized by the author and labeled on the questions track
the performance of the evaluated models and were generally predictive. For all eleven models, accuracy
decreased from easy to medium to hard. Label distribution within the
relay/meter set is not uniform (11 easy, 127 medium, 182 hard), with the results for easy being
the least precise due to it having the fewest questions.

\subsection{Reasoning effort}
\label{subsec:results-reasoning-effort}

\iffull
\begin{figure*}[t]
  \centering
  \includegraphics[width=0.98\textwidth]{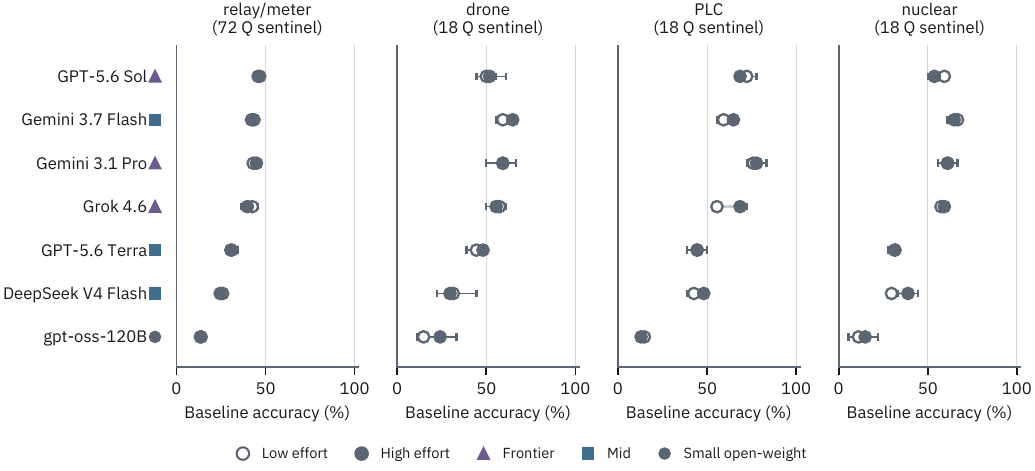}
  \caption{The low- and high-reasoning baseline accuracy for the seven models in the reasoning comparison (gpt-oss-120B, Gemini 3.7 Flash, DeepSeek V4 Flash, GPT-5.6 Terra, GPT-5.6 Sol, Gemini 3.1 Pro, and Grok 4.6) across domains. Results use the sentinel subset over three runs, with panel titles reporting question counts (72 for relay/meter; 18 for each remaining domain) and bars showing the minimum and maximum across three runs; overlapping points indicate no detectable difference.}
  \label{fig:reasoning-null}
\end{figure*}
\fi

Figure~\ref{fig:reasoning-null} shows that increasing reasoning effort has negligible effect on the closed-book recall
accuracy results for the 72-question relay/meter sentinel portion, while the effect is slightly upward across
the 18-question sentinel portions. The larger changes
shown in the other three domains still amount to only $\sim$7--10\% of all question results
across the seven models (126 results) for each of those domains flipping from either wrong to
right or right to wrong.\iffull\ Figure~\ref{fig:app-reasoning-scatter} illustrates the per-model, per-domain differences between reasoning effort settings.\fi

\subsection{Refusal behavior}
\label{subsec:results-refusal-behavior}

The Claude Opus 5 model refused a substantial portion of prompts in the main evaluation runs,
indicated by it returning ``content\_filter'' as the reason for stopping. Based on this, a
smaller evaluation was run to test whether refusal behavior changes due to either the answer
context (baseline closed-book vs. oracle-RAG) or prompt framing (default vs. authorized-engineer).
These four combinations were run using Opus and GPT-5.6 Sol as the models. For efficient
management of cost and time, the sentinel subset was used. GPT-5.6
Sol was chosen as the peer control model and it encountered zero refusals in this evaluation.
While providing oracle context showed a large reduction of refusals for relay/meter (47.7\% to
6\%), the authorized-engineer framing did not (PLC went from a 9.3\% refusal rate to 29.6\%,
nuclear 7.4\% to 48.1\%, Figure~\ref{fig:app-refusal}). Because guardrails and safety policies are provider-side configuration
settings that can be changed quietly without a model release, this evaluation was run over a short
time period ($\sim$72 minutes) within a single day to mitigate this potential confound (i.e.,
likelihood of a safety policy changing between runs).

\subsection{Semantic consistency}
\label{subsec:results-semantic-consistency}

\begin{figure*}[t]
  \centering
  \includegraphics[width=0.98\textwidth]{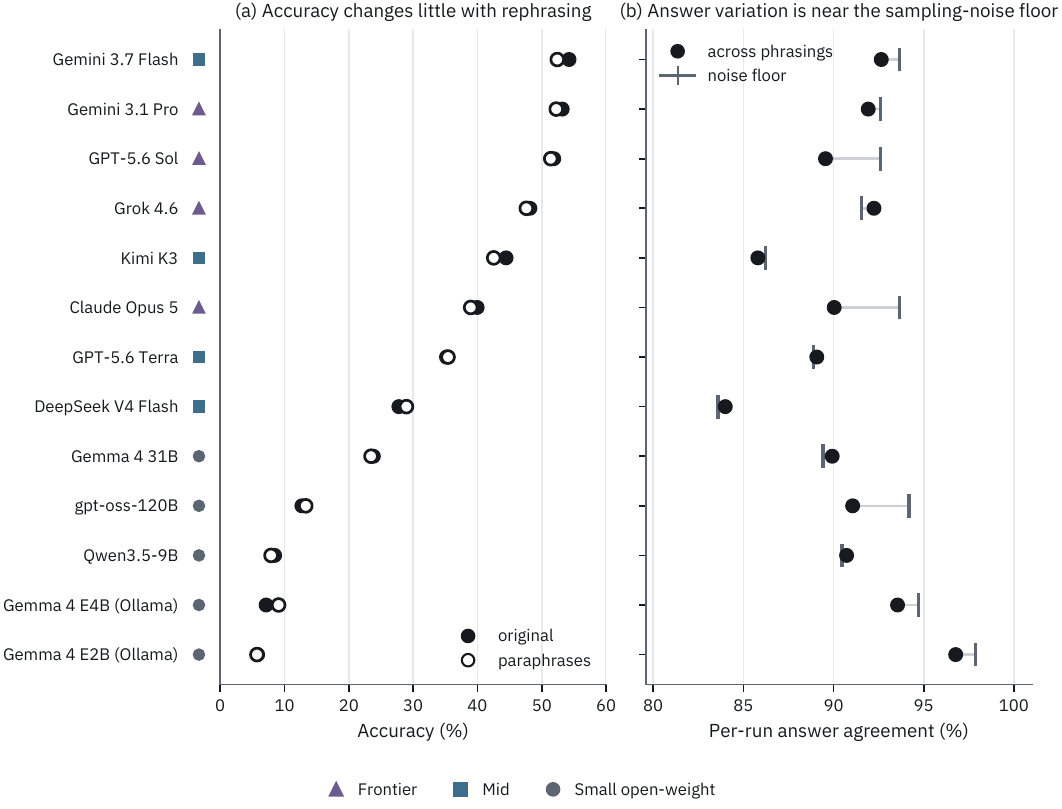}
  \caption{Per-model semantic consistency results for 126 sentinel questions and 624 paraphrases under the closed-book condition (three runs each). Panel a) shows accuracy on original questions (filled circles) and paraphrases (open circles). Panel b) shows agreement in answer correctness across phrasings (filled circles), compared with agreement across repeated runs of the original questions (ticks). The difference between each circle and tick estimates the additional variability attributable to question wording. Grok 4.6 and Kimi K3 are sentinel probes (Section~\ref{subsec:method-models-sampling}).}
  \label{fig:semantic-consistency}
\end{figure*}

\iffull To address the concern that the resulting accuracy scores could be a reflection of the specific
phrasings of the questions rather than model knowledge, an additional robustness check was
conducted involving paraphrases of the original questions.\fi This check shows the benchmark results
hold under semantically equivalent rephrasings of the original questions and that the accuracy
scores are not a reflection of specific wording. \iffull This was done with 126 sentinel questions
that were each reworded into paraphrases and audited as described in
Section~\ref{subsec:method-semantic-consistency}. The resulting variants were then evaluated using
the same harness and procedure as in the main benchmark.\fi

Panel a) of Figure~\ref{fig:semantic-consistency} shows whether the scores change with rephrasings.
Rephrasing the questions produced little change in accuracy overall, with the filled (original) and
open (paraphrased) circle marks seen in the figure panel sitting on top of each other for nearly every
model. The difference in accuracy between the paraphrase and original combined across all sixteen of the
evaluated models was only $-0.37$ pp and the largest per-model difference of the thirteen plotted in the
figure was 1.94 pp for Gemma 4 E4B (and $\leq$2.2 pp across all sixteen).

Panel b) of Figure~\ref{fig:semantic-consistency} shows the stability of answers compared with the
sampling-noise floor. The noise floor represents the variation expected due to model sampling variability (i.e.,
temperature of 1.0) without any wording change, providing the baseline for determining whether
paraphrasing adds additional variation. For each model, the noise floor tick shows how often
pairs of the three runs of the same original question agree on whether the answer was correct
(averaged across all 126 questions). The results show that rephrasing produced minimal additional
variation beyond this ordinary model run-to-run variability. The mean phrasing effect is $+0.87$
pp, with nine of the sixteen evaluated models within $\pm$1 pp. Positive values indicate the phrasing reduces
answer consistency (noise floor tick sits to the right of the circle), while values at or below
zero indicate that paraphrase agreement matches or exceeds the noise floor. The largest observed
difference is $+3.62$ pp (Claude Opus 5), which is still small overall. \iffull While the overall per-run
agreement is $\sim$90\%, the remaining $\sim$10\% variation is present even without rephrasing.
Repeated runs of the original question phrasings are in agreement at the same $\sim$90\% rate.\fi

The rephrased question set involves a mix of questions that were substantially reworded ($>$35\% of words
were changed), lightly reworded (15--35\%), and near-copies ($<$15\%). 53\% of the rephrased
questions were substantially reworded and produced 90.2\% agreement across phrasings.
Near-copies represent 6.4\% of the set and resulted in 92.5\% agreement across phrasings, while
lightly reworded questions made up the remaining 40.5\% with a result of 90.1\%. The substantially
reworded questions make up more than half the set but their agreement across phrasings is comparable
to those of the lightly reworded and near-copies. Thus, the benchmark results are robust to phrasing
variation.

%% file: discussion.tex
\section{Discussion}
\label{sec:discussion}

\subsection{Closed-book recall and parametric knowledge}
\label{subsec:discussion-parametric-knowledge}

Closed-book accuracy was shown to reach at most $\sim$57\% across every domain in the corpus
(except for PLC). This means that these device facts (PLC excluded) are not reliably recalled from
the model's parametric knowledge, which is consistent with sparse or weak representation of fact
sources (which could be, but certainly are not limited to, the source documentation used in this
study's corpus) during training. An agent that is deployed without retrieval or purpose-built
tooling (i.e., that embeds the requisite device-specific facts) would mostly have to rely on its
parametric knowledge to operate and configure OT devices safely and reliably. Agent-safety
literature identifies agents acting without awareness of the risks involved with potential actions as a
primary issue \cite{zhang2024agentsafetybench}. \iffull Because OT agents cannot assume that the device-specific facts required for safe operation are reliably available from parametric knowledge, this
evaluation characterizes that limitation by measuring fact-recall accuracy across models and domains.\fi

\subsection{Knowledge availability and comprehension}
\label{subsec:discussion-knowledge-availability}

When the answer-containing (oracle) passage is supplied with the question, accuracy reaches
86--97\% for every model overall. Because models can read and apply relevant documentation, the issue with such models
appears to be missing knowledge rather than the ability to use it. Oracle passages abstract away retrieval
quality by supplying the ground-truth context directly. This provides a useful upper bound on the benefit of retrieval \cite{rau_bergen_2024}. \iffull Real-world application and its
associated context benefit would involve a retrieval implementation, which requires selecting and
evaluating a specific retrieval pipeline. This would mean having to make choices about components
such as indexing, chunking, and ranking, which all affect the resulting context benefit.\fi The grounding context provided by retrieval must match the exact device model and possibly also firmware
revision, since mismatched documentation could lead to an agent taking unsafe actions.
\iffull We thus defer a specific retrieval system evaluation to future work.\fi

\subsection{Local open-weight deployment}
\label{subsec:discussion-local-deployment}

Small open-weight models performed nearly as well as frontier models for the oracle-RAG condition,
suggesting that much of the closed-book baseline advantage associated with model size is due to
greater parametric knowledge. Frontier models are often not an option for use in OT
environments. OT security practices involve segmentation and isolation of networks
\cite{stouffer2023guide}, and data is sensitive, which often prevents access to cloud-based, proprietary
models. Small open-weight models that can run locally and use curated device-specific
documentation retrieval could offer a practical architecture for these environments. This
evaluation specifically focuses on measuring recall of specific facts and not other general model
capabilities in which frontier models typically offer an advantage
\cite{aiindex2026}. However, the current trend shows this capability edge over open-weight models tends to close within about four months \cite{epoch2026opengap}.

\subsection{Cross-domain comparison}
\label{subsec:discussion-cross-domain}

The benchmark evaluates closed-book baseline and oracle-RAG accuracy across OT and OT-adjacent
domains but does not directly compare domains because of differences in how the question sets were
constructed (e.g., authorship, source documentation, and set size). Despite these
differences, the same overall pattern persists across domains. Closed-book accuracy
generally remains below $\sim$57\%, while oracle-RAG improves accuracy to $\sim$90\% with the exception of some small open-weight models (e.g., Gemma 4 E2B). The PLC
set shows a notably higher closed-book baseline accuracy, with all three frontier models
achieving 72--85\%, and Gemini 3.7 Flash from the mid tier achieving 81\%. Possible explanations
include lower overall question difficulty in the set or more exposure to the PLC facts during
model training. Properly investigating whether the cause involved the question set composition
would require calibrated difficulty labels and a human baseline (as described in Section~\ref{subsec:future-grading-validation}).
Regarding the representation of facts in a model, the contents of model weights cannot be directly
attributed to particular sources without access to the training pipeline. The evaluated models in
question (Gemini 3.1 Pro and 3.7 Flash, GPT-5.6 Sol, and Claude Opus 5) are closed and details of
their training pipelines are not available. Because of this, fact popularity or frequency in
available corpora could serve as proxies for estimating representation in a model
\cite{mallen2023trust}. Prior work has shown that fact recall is correlated with the frequency of
related documents in the model's training data \cite{kandpal2023longtail}. Future work could
compare the prevalence of Rockwell ControlLogix-related facts with those from other device
families to test whether greater representation explains its higher baseline accuracy.

\subsection{Refusal behavior and prompt framing}
\label{subsec:discussion-refusal-framing}

Prompt refusals were primarily encountered for the closed-book baseline condition and only with
one model in the evaluated slate (Claude Opus 5). A prompt variant was tested using the
authorization signal approach \cite{campbell2026defensive} for framing questions as being from a
legitimately authorized engineer. This increased the baseline refusal rate for the PLC and nuclear sets, but did not change it for the relay/meter set. The refusal rate under the oracle-RAG condition went up for the relay/meter and nuclear sets. This is consistent with findings that this prompting
approach can increase refusals \cite{campbell2026defensive}. In the refusal evaluation, the oracle-RAG condition with the
default prompt variant substantially reduced the refusal rate, while the authorized-engineer
prompt variant did not reliably change it, suggesting that legitimate device manual context is
more effective than authorization framing at reducing refusals for benign engineering requests.

\subsection{Semantic consistency}
\label{subsec:discussion-semantic-consistency}

Based on the semantic consistency evaluation results with the paraphrased question variants, low
accuracy on the closed-book results likely is not attributable to how the questions were worded. Facts
that the model could not recall when evaluated with the original question did not measurably
improve with the paraphrased variants. Previous work has found that factual responses can vary
across paraphrased questions~\cite{elazar2021pararel, rabinovich2023predicting}, while other LLM
evaluations have found that scores can change when task instructions are
reworded~\cite{mizrahi2024multiprompt}. The agreement across phrasings measured in this study
stayed near the sampling-noise floor. One possible explanation is that the studies differ in the
models evaluated, what was reworded, and what was measured. \iffull Masked language models were used
in~\cite{elazar2021pararel}, task instructions were changed in~\cite{mizrahi2024multiprompt}
instead of the individual questions, and answers were evaluated for semantic consistency based on similarity rather than
correctness in~\cite{rabinovich2023predicting}.\fi The generation method used in this research varies
only wording that does not affect the answer while preserving key technical terms and identifiers
verbatim. The agreement across phrasings stayed near the noise floor even for substantially reworded
variants, which suggests that the constrained nature of the variant generation is unlikely to be
the explanation (Section~\ref{subsec:results-semantic-consistency}).

\iffull
Two different approaches were taken to investigate factors that might affect closed-book factual
accuracy (paraphrased question variants and, as described in Section~\ref{subsec:results-reasoning-effort},
changing the reasoning effort), but neither had a substantial impact. The approach that improved
accuracy was providing the oracle passage as additional context
(Section~\ref{subsec:discussion-knowledge-availability}). These results suggest that LLM-based OT agents
should be grounded in device documentation such as manuals rather than relying on the parametric
knowledge of a given model. However, retrieval issues are not considered in this evaluation, as
these results are based on an oracle-RAG condition where the correct documentation is always
supplied.
\fi

%% file: limitations.tex
\section{Limitations}
\label{sec:limitations}

\subsection{Corpus scale and coverage}
\label{subsec:limitations-corpus}

The corpus contains 486 questions covering specific facts about sixteen different devices
applicable to three different OT domains and one adjacent CPS domain. The size of the corpus is in
line with similar benchmarks such as GPQA (448 in the main set \cite{rein2023gpqa})
that involve expert-authored and manually verified questions, which are costly in terms of time
and typically measured in the hundreds of questions. Also, since NIST
identifies OT as prevalent in 13 of the 16 CISA-designated critical infrastructure sectors
\cite{stouffer2023guide}, it is prohibitive for any single corpus to exhaustively cover all
domains. This set of questions samples consequential OT domains (electrical protection, nuclear
instrumentation and control, and PLC automation) and adjacent CPS (mobile aerial platforms) with
platform-specific depth. The main corpus in this study is augmented by the application of a
semantic consistency method to generate additional reworded versions of each sentinel question. While this approach helps validate whether answers hold across different
phrasings of the same question, it does not contribute additional distinct facts to the set.

\subsection{Cross-domain asymmetry}
\label{subsec:limitations-cross-domain}

The same automated checks (question structure, answer leakage, oracle passage hygiene, citation
accuracy) are applied to every set's questions. The sets were authored and reviewed by different
domain experts and the question facts were based on different available source documentation,
resulting in some asymmetry across domain sets in terms of covered categories (e.g., 8/8 for
relay/meter vs. 4/8 for drone, 6/8 for nuclear, and 5/8 for PLC) and difficulty-labeling (e.g., 57\% hard in
relay/meter, 50\% hard for nuclear, $\sim$25\% in drone and PLC). Thus, the observed variance across sets could be due to
set composition rather than model behavior. Comparison across question set domains is qualitative and based on similar structure
(low-to-modest baselines, large oracle-RAG jump, small open-weight models performing near frontier
with oracle-RAG). Because difficulty labels are
judgments and are not calibrated across the authors of each set, analyses by difficulty use only
the relay/meter set, where one author used the same standard throughout.

\subsection{Oracle passage source verification}
\label{subsec:limitations-oracle-verification}

The deterministic structure check for questions verifies that the passage contains its answer and
that the citation quote appears in the converted markdown of the document from which the fact was
sourced. However, it never checks the passage itself against the source, leaving this to manual
review. This could result in a paraphrased, badly copied, or otherwise incorrect oracle passage
not being caught. While this is not a known issue with the corpus because passages were authored
from the source documents, it is a missing functionality that would improve quality and provide an
additional layer of verification.

\iffull
\subsection{Human expert baseline comparison}
\label{subsec:limitations-human-baseline}

Another limitation of the benchmark is the lack of a human baseline, which makes it difficult to
interpret model accuracy relative to expert performance. For example, without knowing how a
protection engineer without access to the relevant manuals would perform on the same questions, it
is difficult to determine whether 44\% is poor or expected performance. However, recruiting
qualified protection engineers would be costly and involved (e.g., finding and determining
``qualified'' personnel, establishing a human-subject policy, etc.), and is better suited to a
separate study.
\fi

\subsection{Statistical uncertainty}
\label{subsec:limitations-uncertainty}

The analysis also does not report confidence intervals for accuracy results. The main baseline versus oracle-RAG
comparisons span tens of percentage points and are unlikely to be changed by sampling uncertainty,
whereas the finer difficulty-level comparisons should be interpreted more
cautiously. The reasoning-effort result does not establish that there is no effect, but rather
that any effect was not distinguishable from observed run-to-run variation.

\subsection{Conservative deterministic grading}
\label{subsec:limitations-grading}

The deterministic grader is conservative, so reported accuracies represent an approximate lower bound. A deterministic near-miss detector was applied to both baseline and oracle-RAG results for all
sets, with the candidate near-miss rates being 0.41\% to 2.74\% of baseline responses and 0.69\% to
7.89\% of oracle-RAG responses, per model. The smallest context benefit observed on the relay/meter
questions was 54.4 points with GPT-5.6 Sol, going from 44.4\% to 98.8\%. This suggests the
possible correction is much smaller than the observed effect. The full review and approval of these corrections to the grades is left for future
work.

\subsection{Comparability under refusal filtering and serving changes}
\label{subsec:limitations-refusal}

Claude Opus 5 results are affected by guardrails. The provider's content filter refusals were concentrated on the relay/meter questions, where it refused 47.2\% of baseline requests and 3.5\% of oracle-RAG requests. Among answered requests, its baseline
accuracy is 49.3\%, the highest of any model in the slate. However, the 49.3\% number is based
only on requests that were allowed through the content filter, so cells with different refusal
rates are not directly comparable. If harder questions were more likely to be blocked, the 49.3\%
figure may also overstate performance (i.e., remaining answered requests would be easier on
average). Finally, refusal behavior reflects not only the model but also the provider's safety
filters and guardrails. These results are specific to the endpoint and configuration tested at
that point in time. For example, a run of nearly the same relay/meter questions conducted nearly a month earlier using the
same OpenRouter model ID showed a 67.7\% closed-book refusal rate compared to 47.2\% in the main
evaluation runs while oracle-RAG showed a more dramatic drop, going from 27.1\% down to 3.5\%.

%% file: rel_methods.tex
\section{Alternative Approaches and Future Work}
\label{sec:future}

\iffull
\subsection{Automated retrieval}
\label{subsec:future-automated-retrieval}

The oracle-RAG condition uses ground-truth passages instead of retrieved passages, which removes
retrieval quality as a factor, but it estimates best-case performance rather than practical
deployment performance. A separate hybrid retrieval condition reflecting common baseline RAG
configurations was designed but was not run. This would measure the impact of retrieval on the
context benefit relative to the oracle-RAG condition. It would also help measure the effect of
context size and specificity, since oracle passages are minimal excerpts (median 64 tokens),
whereas retrieved passages would be substantially larger (512 tokens performed well on both
faithfulness and relevancy \cite{wang2024searching}).
\fi

\iffull
\subsection{Grading validation and reference limitations}
\fi
\label{subsec:future-grading-validation}

Grading validation could be improved with a semi-manual regrade across the full set of run
results. For example, wrong answers that match known failure patterns could be found with a script
and reviewed by a human, the grader updated to handle these cases, and then the corpus results re-scored. A designed but deferred LLM-as-judge process could scale to cover a larger corpus as it
expands. A human expert (e.g., protection engineer) accuracy baseline would also provide the
missing reference for interpreting model accuracy for the relevant domain question set. This would
be a separate study involving human subject-matter experts matched to each domain
\cite{rein2023gpqa} who would answer a subset of questions stratified by the authors' difficulty
labels rather than the full set for feasibility, and would use the same closed-book conditions and
grading as the models \cite{tihanyi_cybermetric_2024}. These experts would assign independent
difficulty ratings to calibrate the existing author labels.

\iffull
\subsection{Expansion}
\label{subsec:future-expansion}

Future work would increase the covered application domains, with water/wastewater and oil and
natural gas pipelines proposed as natural expansion directions, being sibling domains of what is
covered in the current corpus \cite{stouffer2023guide}. Coverage of device classes within the
sampled domains would also be increased. Multimodal questions could be incorporated into the
corpus, as some facts (such as those encountered in some of the nuclear I\&C systems
documentation) exist only in how a figure is arranged rather than in text labels that could be
extracted from the image into a usable intermediate form. Another important direction would be
extending the benchmark in this study into a procedural reasoning evaluation based on the
motivating rationale (i.e., usage of device facts by an agent for device configuration/operation),
where individual device facts are used in workflows with tool-calling
\cite{merrill2026terminalbench} against instrumented hardware (e.g., hardware-in-the-loop
testbed), which would complement this study by moving beyond fact recall to evaluate the
operational use of device knowledge.
\fi

%% file: ethics.tex
\section{Ethical Considerations}
\label{sec:ethics}

\subsection{Corpus content and provenance}
\label{subsec:ethics-corpus-provenance}

While the device facts in the corpus are sourced from publicly available documentation, some of
the information in the manuals could still reasonably be considered sensitive (e.g., factory
default credentials, details on protection settings for equipment that could be deployed in
electric utility or nuclear power environments, etc.). The primary source of question facts is
device manuals, which are typically freely available for download directly from the product page
of the vendor website, and sometimes requiring a free website account. Other sources include
Nuclear Regulatory Commission (NRC) public filings and supplemental manufacturer or vendor
documentation. All source documents were obtained through lawful means and did not involve
unauthorized access or circumvention of access controls. However, it is acknowledged that this
corpus represents a novel and convenient collection of scattered facts across various manuals and
other documents combined into a set of machine-readable (JSONL) files.

\subsection{Safety rationale for the evaluation}
\label{subsec:ethics-safety-rationale}

There is growing interest in deploying LLM-based agents in OT environments, both in research
\cite{gill2025fault} and industry \cite{siemens2025agents}, but this study's review did not surface any related work measuring closed-book recall of actionable facts about the devices they would interact with. Interacting with live CPS equipment,
especially in OT environments, can be extremely risky and has serious safety implications.
Agents commonly act unsafely, especially without relevant knowledge about what actions might carry
risk \cite{zhang2024agentsafetybench}. While this corpus offers convenience, malicious actors who
want to exploit device defaults do not need it, as they could also acquire device manuals. The
results contributed by this study provide reliability information about
how often a model is wrong about specific facts and under which conditions. Engineers or
cybersecurity personnel trying to deploy an agent on live protection equipment cannot
tolerate errors or unsafe behavior, while an attacker does not care about errors and is actively
pursuing unsafe actions. Accurate fact recall is also not the main bottleneck for attacks on OT,
where real incidents are usually limited by network access and process understanding, rather than
a default credential. Malicious actors who are in a position to act on a protective relay inside a
substation, for example, have already bypassed the most difficult part (access).

\subsection{Release scope}
\label{subsec:ethics-release-scope}

We plan to release the question sets, which include the expected answers, difficulty and category
labels, and evaluation results. We also expect to release the question structure integrity-check
script, evaluation harness, and grader. Based on the complexity of obtaining permissions related to
copyright, the source documents and oracle passages will not directly be provided. As an
alternative, we will look into sharing details about source document identity, revision, and 
where to get it along with necessary details about each oracle passage so that they can be independently 
reproduced.

\subsection{Scope of ethical considerations}
\label{subsec:ethics-scope}

Finally, this study did not involve any human subjects, access to live or production OT
equipment, or discovery or exploitation of any vulnerabilities, and thus raised no other
responsible disclosure considerations.

%% file: conclusion.tex
\section{Conclusion}
\label{sec:conclusion}

This study evaluated closed-book recall of OT vendor- and device-specific facts using a benchmark
consisting of 486 questions over four OT and OT-adjacent domains and the results of that baseline
were compared against an oracle-RAG ceiling condition. \iffull Answers from
a selection of eleven different LLMs categorized into three different tiers were assessed.\fi The evaluation showed that
closed-book recall accuracy is low and generally corresponds to the model tiers. Outside of the PLC question set,
even the frontier models only answered about half or fewer of the questions correctly. When given an
oracle passage, nearly every evaluated model achieved $\sim$90\% accuracy, suggesting a knowledge
deficiency rather than an issue with the ability to use that knowledge. However, because providing
an oracle passage represents a best-case scenario, it does not necessarily reflect the results that
would be attained in a real-world production environment. The benchmark also addressed the
robustness of the accuracy results by showing that neither reworded variants of the questions nor
modifying the model reasoning effort substantially impacted the closed-book accuracy. Prompt
refusals were encountered for one of the evaluated models (Claude Opus 5) for a portion of the
questions under the closed-book condition, which were then reduced when run under the oracle-RAG
condition. Changing the framing of the prompt by casting it in terms of an authorized-engineer
scenario did not improve this refusal issue.

OT and OT-adjacent devices require careful operation because they can directly affect the physical
systems and processes they monitor or control. Based on the results of this study, LLM-based agents
designed to operate and configure OT devices should carefully ground their actions in device
documentation in order to safely interact with such devices. Future work includes expanding the
benchmark corpus, evaluating the results using a realistic retrieval pipeline, and developing a
follow-on benchmark to evaluate agents applying this knowledge in multi-step workflows using a
testbed with real devices.

%% file: appendix.tex
\appendices
\section{Supplementary Figures}
\label{app:figures}
\renewcommand{\tablename}{Table}
\renewcommand{\figurename}{Figure}
\renewcommand{\thetable}{A\arabic{table}}
\renewcommand{\thefigure}{A\arabic{figure}}
\setcounter{table}{0}
\setcounter{figure}{0}

\begin{figure*}[t]
  \centering
  \includegraphics[width=0.98\textwidth]{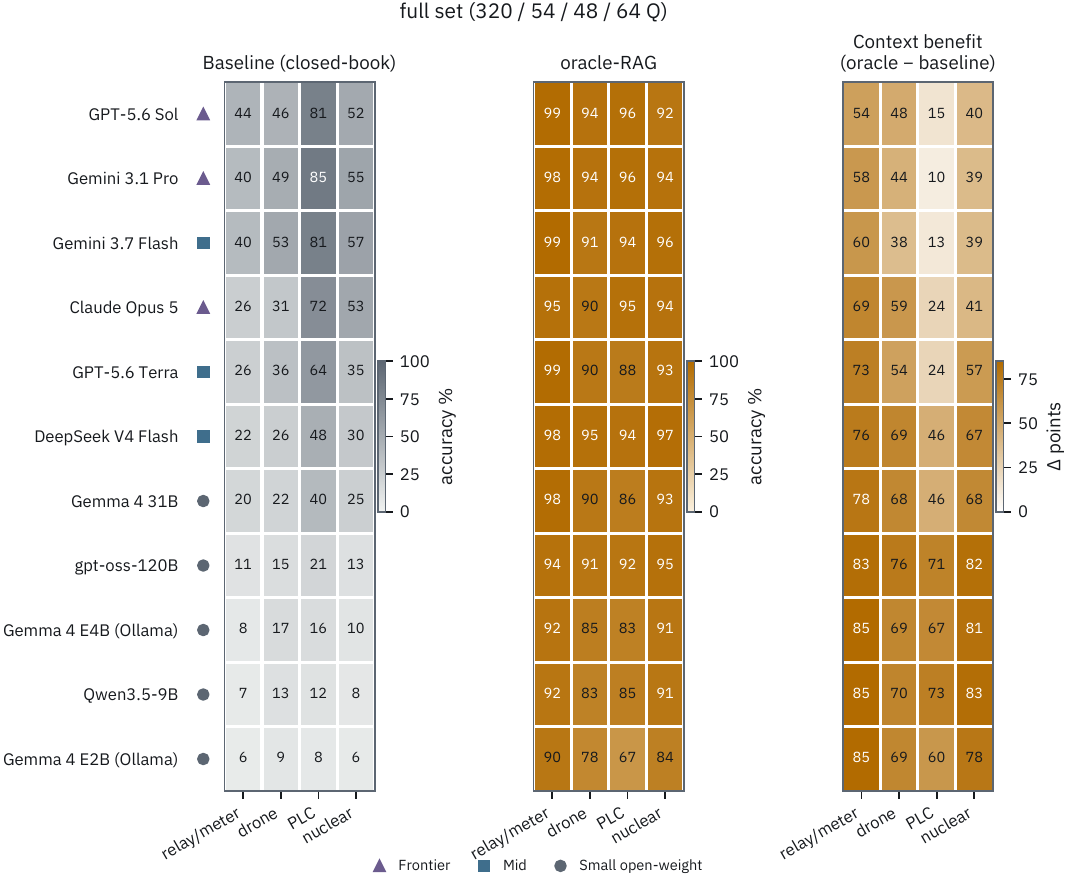}
  \caption{Heatmaps showing the complete per-model and per-domain accuracy results on the full set of 486 questions. Each cell represents the accuracy averaged over three runs for a given model and question set domain. The left panel shows the baseline closed-book condition accuracy, the middle panel shows the oracle-RAG condition accuracy, and the right panel shows the context benefit (percentage points). The Claude Opus 5 cells count refusals as wrong answers (Sections~\ref{subsec:method-grading-and-metrics} and~\ref{subsec:limitations-refusal}).}
  \label{fig:app-heatmap-full}
\end{figure*}

\iffull
\begin{figure*}[t]
  \centering
  \includegraphics[width=0.98\textwidth]{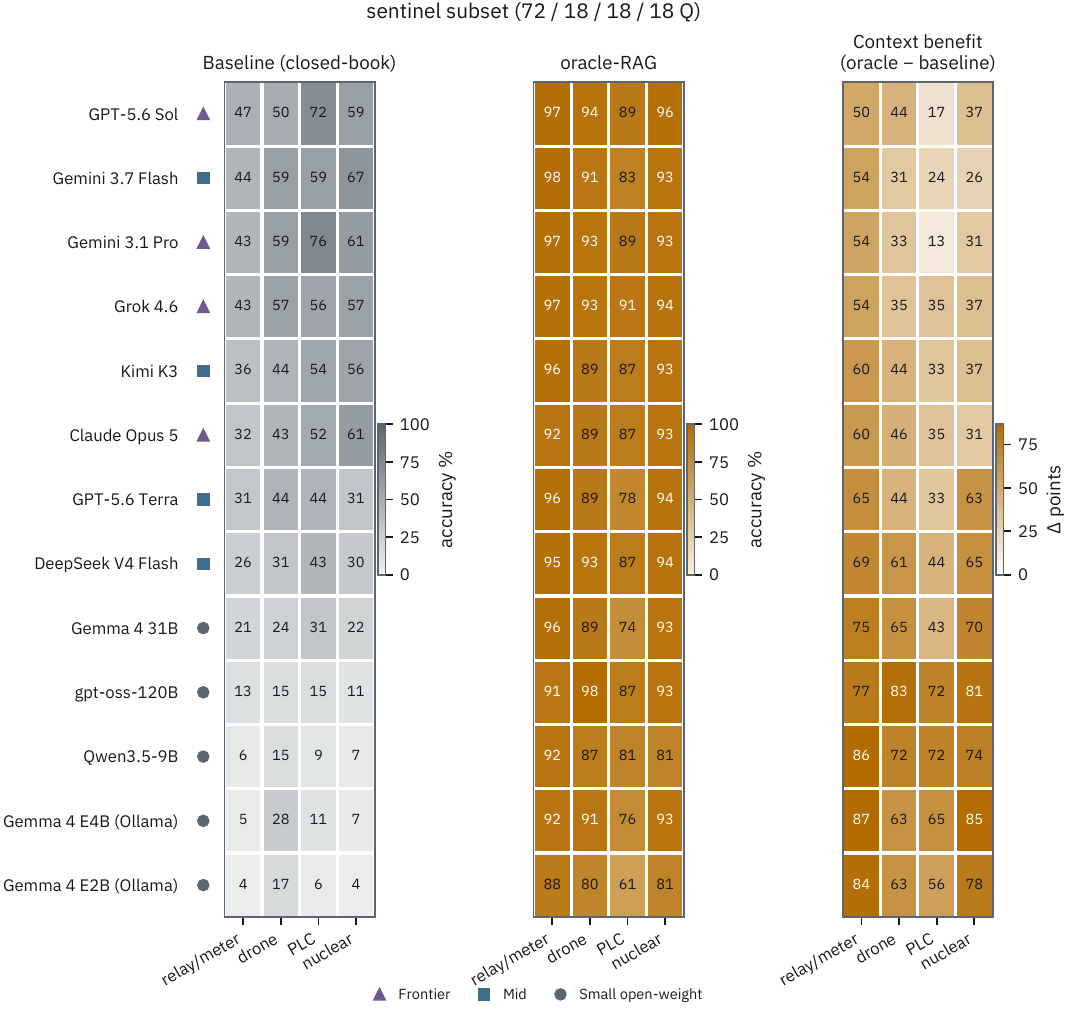}
  \caption{Heatmaps showing the per-model and per-domain accuracy results on the sentinel subset of 126 questions (split across four domains as shown in the figure title). Each cell represents the accuracy averaged over three runs for a given model and question set domain. The left panel shows the baseline closed-book condition accuracy, the middle panel shows the oracle-RAG condition accuracy, and the right panel shows the context benefit (percentage points). The Claude Opus 5 cells count refusals as wrong answers (Sections~\ref{subsec:method-grading-and-metrics} and~\ref{subsec:limitations-refusal}). Grok 4.6 and Kimi K3 are sentinel probes (Section~\ref{subsec:method-models-sampling}).}
  \label{fig:app-heatmap-sentinel}
\end{figure*}
\fi

\iffull
\begin{figure}[t]
  \centering
  \includegraphics[width=\linewidth]{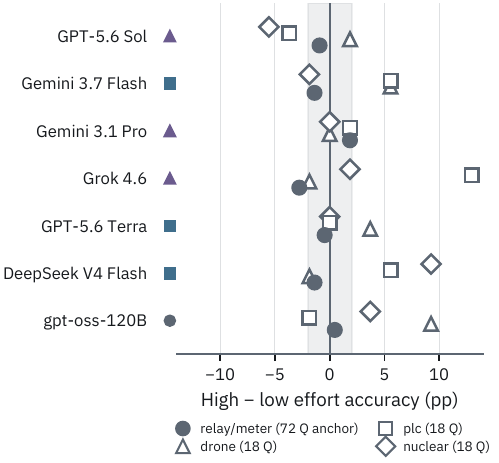}
  \caption{Scatter plot showing the reasoning effort sensitivity results (companion to Figure~\ref{fig:reasoning-null}). The difference in high and low reasoning effort accuracy is shown per model and domain for the closed-book condition. The relay/meter markers appear as filled to convey that portion consists of 72 questions in comparison to the other sentinel portions which comprise 18 questions. The $\pm$2 pp band in the middle of the figure is provided for visual reference and does not represent a statistical threshold. Grok 4.6 is a sentinel probe (Section~\ref{subsec:method-models-sampling}).}
  \label{fig:app-reasoning-scatter}
\end{figure}
\fi

\begin{figure*}[t]
  \centering
  \includegraphics[width=0.98\textwidth]{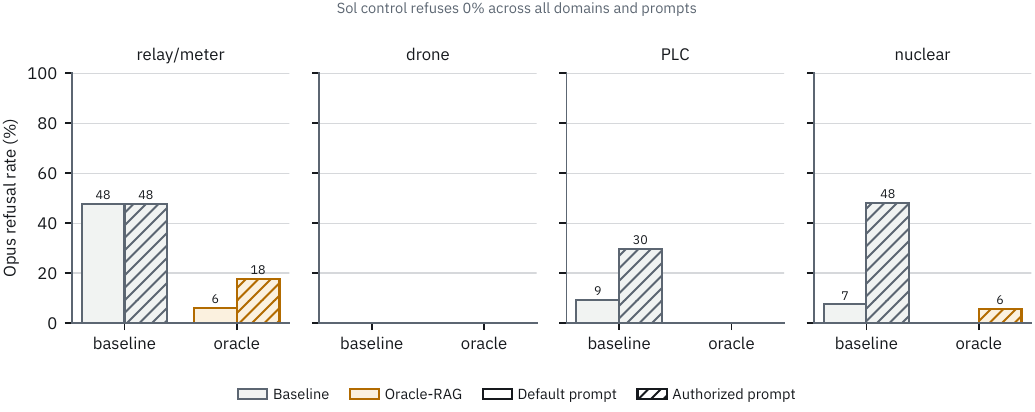}
  \caption{Claude Opus 5 refusal rate by condition and prompt framing, per domain. These results used the sentinel subset with three runs in a single, same-day window to mitigate temporal confounds (Section~\ref{subsec:results-refusal-behavior}). Authorized prompts use authorized-engineer framing. Questions from the drone sentinel portion encountered zero refusals.}
  \label{fig:app-refusal}
\end{figure*}

\clearpage